\documentclass[conference]{IEEEtran}
\usepackage{times}
\usepackage[numbers]{natbib}
\usepackage{amsmath,amssymb,booktabs,graphicx,tabularx}
\usepackage{pgfplots}
\pgfplotsset{compat=1.18}
\usepackage{placeins}
\usepackage[bookmarks=true,hidelinks]{hyperref}

\newcommand{\papertitle}{FreeStrike: Learning Humanoid Badminton with Compatible Task Objectives}
\newcommand{\pos}[1]{\left[#1\right]_+}

\newcommand{\affmark}[1]{\textsuperscript{#1}}
\newcommand{\authoremail}[1]{\href{mailto:#1}{\nolinkurl{#1}}}

\author{%
  \IEEEauthorblockN{%
    Bozhou Chen\affmark{1,2,3,4,*}\quad
    Xingyun Wang\affmark{1,3,4,*}\quad
    Rui Yang\affmark{5}\quad
    Xingyang Gong\affmark{5}\quad
    Yixin Zhu\affmark{6,7,\ddag}\quad
    Wenxin Li\affmark{1,3,4,\dag}}
  \IEEEauthorblockA{%
    \affmark{1}School of Computer Science, Peking University, Beijing, China
    \quad \affmark{2}Booster Robotics Technology Co., Ltd., Beijing, China\\
    \affmark{3}National Key Laboratory of Intelligent Parallel Technology, Beijing, China\\
    \affmark{4}Beijing Key Laboratory of Software and Hardware Cooperative Artificial Intelligence Systems\\
    \affmark{5}School of Electronics Engineering and Computer Science, Peking University, Beijing, China\\
    \affmark{6}Institute for Artificial Intelligence, Peking University
    \quad \affmark{7}School of Psychological and Cognitive Sciences, Peking University}
  \IEEEauthorblockA{%
    \authoremail{2301111899@stu.pku.edu.cn}\quad
    \authoremail{2300013217@stu.pku.edu.cn}\quad
    \authoremail{2400015416@stu.pku.edu.cn}\quad
    \authoremail{bre@stu.pku.edu.cn}\\
    \affmark{*}Equal contribution
    \quad \affmark{\dag}Primary corresponding author: \authoremail{lwx@pku.edu.cn}
    \quad \affmark{\ddag}Co-corresponding author: \authoremail{yixin.zhu@pku.edu.cn}}
}

\hypersetup{
  pdftitle={\papertitle},
  pdfauthor={Bozhou Chen, Xingyun Wang, Rui Yang, Xingyang Gong, Yixin Zhu, Wenxin Li}
}
\definecolor{ink}{HTML}{193348}
\newcommand{\markerview}[2]{%
 \begin{tikzpicture}
  \clip (0,-.095\linewidth) rectangle (\linewidth,-.972\linewidth);
  \node[anchor=north west,inner sep=0pt,outer sep=0pt] at (0,0)
    {\includegraphics[width=\linewidth]{appendices/deployment/manual_alignment_#1.png}};
  \begin{scope}[x={\linewidth/1100},y={-\linewidth/1100}]
   \foreach \id/\px/\py in {#2}{
    \node[fill=ink,text=white,font=\sffamily\bfseries\scriptsize,
       inner sep=0pt,circle,minimum size=7.7pt] at (\px,\py) {\id};
   }
  \end{scope}
 \end{tikzpicture}%
}

\begin{document}
\title{\papertitle}
\pagestyle{plain}
\maketitle
\thispagestyle{plain}
\begin{abstract}
Humanoid badminton couples whole-body balance, precise racket--shuttle contact, and control of the outgoing shuttle. We present FreeStrike, a reinforcement learning system that trains whole-body policies to satisfy these objectives jointly. Its balance reward admits a range of striking postures, and its approach reward scores the closest racket--shuttle encounter within a descending flight window. The outgoing-shot reward is conditional on contact with the intended racket face and a valid body state at the time of reward. In earlier court-return simulations, a clear policy hit the shuttle without a fall or excessive-tilt termination on 99.84\% of attempts, and separately trained clear, drop, and lift policies reached their target regions on 64.65--82.23\% of attempts. Across 27 hardware sessions, 54 of 84 identified feeds (64.3\%) met the outgoing speed and direction criteria, with a median outgoing speed of 12.48\,m/s among the qualifying shots.~{\urlstyle{same}\url{https://github.com/ailab-pku/BadmintonLab-Motion/tree/main}}
\end{abstract}

\section{Introduction}
\label{sec:introduction}

In humanoid badminton, the robot has a brief opportunity to meet a descending shuttle. Making contact is only part of the task: the robot must also control where the shuttle goes and maintain balance through the swing. A clean hit can still send the shuttle into the net, and a fast outgoing shot can leave the robot unable to recover.

These objectives constrain one another. A lunge can extend the robot's reach while changing which swings it can execute. Two swings that reach the shuttle at the same point can impart different velocities because their racket speeds and orientations differ. Conversely, the motion needed for a deep clear may leave less room for recovery than a softer drop. The challenge is to train balance, contact, and shot control together while leaving the robot free to choose how to move.

We present FreeStrike, a reinforcement learning approach built on two principles for compatible task objectives. First, preserve multiple ways to meet each prerequisite: the balance reward admits a range of body poses, and the approach reward scores the closest racket--shuttle encounter within a descending flight window. Second, make downstream credit conditional on its prerequisites: the outgoing shot earns credit only if the hit used the assigned racket face and the robot's body state is valid when the credit is paid. These objectives leave the policy free to choose its footwork, swing, and contact timing while specifying what the strike should achieve.

In earlier court-return simulations, separately trained clear and drop policies used the same rear-court feed configuration and sent shuttles to deep and short target regions, respectively. Across 27 hardware sessions, 54 of 84 identified feeds met the outgoing speed and direction criteria. The simulation evaluation measures placement; the hardware evaluation measures outgoing flight rather than landing.

\begin{figure*}[!t]
\centering
\includegraphics[width=\textwidth]{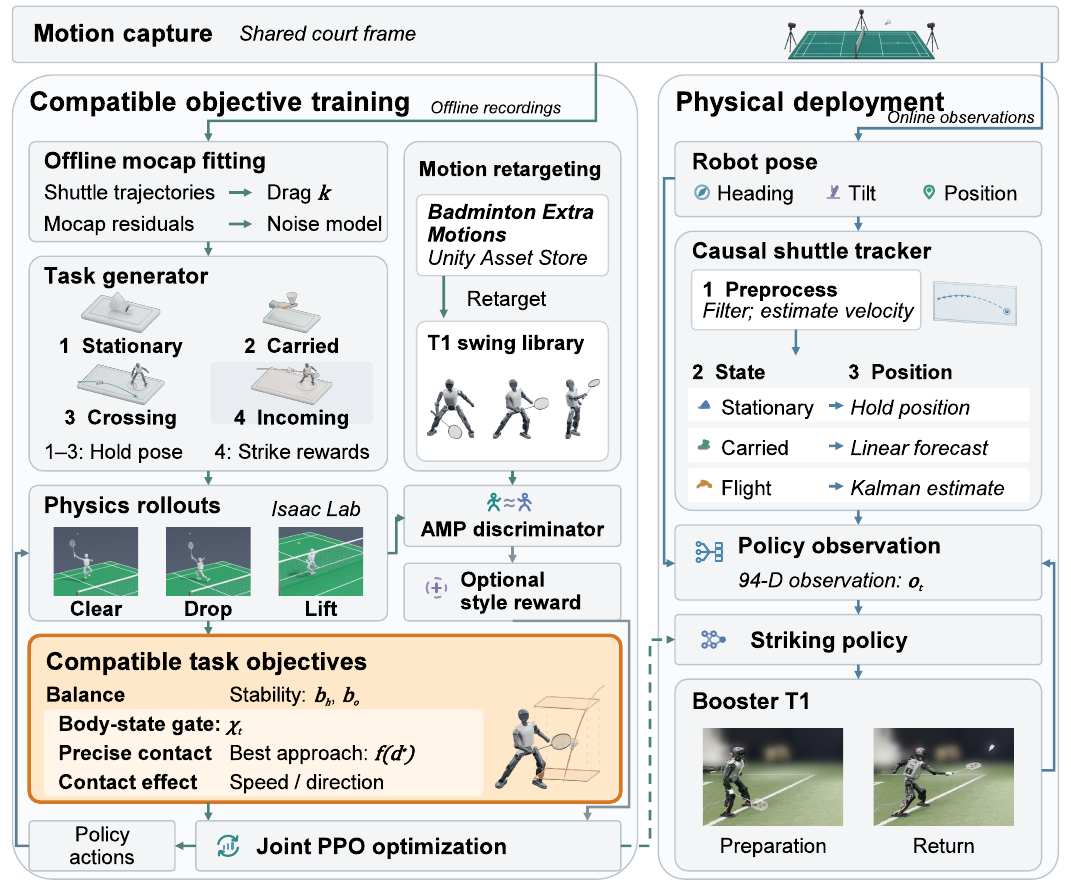}
\caption{FreeStrike training and deployment share a motion-capture court frame. PPO jointly optimizes task objectives with optional AMP guidance. The dashed arrow transfers the actor and observation normalizer to T1. Images show simulated clear, drop, and lift motions and physical preparation and return.}
\label{fig:system_overview}
\end{figure*}

\section{Related Work}
\label{sec:related}

Learned humanoid controllers can negotiate uneven terrain and respond to disturbances~\citep{radosavovic2024locomotion}, as well as chase and kick a soccer ball using onboard vision~\citep{wang2026soccer}. In racket sports, recent humanoids rally in table tennis using onboard vision~\citep{ren2026smash}, aim returns at strategically chosen targets~\citep{dong2026player}, and sustain tennis rallies with human partners~\citep{zhang2026latent,tian2026athlete}. These systems differ in how they choose where to meet the ball: HITTER plans when and where to strike~\citep{su2026hitter}, POINT ranks contact times by predicted returns~\citep{ren2026point}, and PACE relaxes guidance toward a predicted target late in flight~\citep{hu2026pace}. In badminton, drag rapidly slows the shuttle~\citep{cooke1999shuttlecock,chan2012badminton}, and the robot must intercept it before it touches the floor while leaving room for the intended swing. \citet{ma2025badminton} coordinate a quadruped and its racket arm using predicted swing targets. On humanoids, \citet{liu2026annealed} use a designated intercept during training even for their prediction-free actor; their follow-up adds landing control as the final curriculum stage~\citep{liu2026beyond}. \citet{chen2026humanlike} specify target hit and recovery states, while \citet{cui2026dynamic} select strokes online and demonstrate forehand, backhand, and jump returns. A designated intercept gives precise guidance, but can penalize an equally useful contact elsewhere. FreeStrike instead scores the closest encounter the robot achieves within a flight window and evaluates the strike by the resulting shuttle motion.

\section{Principles for Compatible Task Objectives}
\label{sec:compatibility}

For a given incoming flight, let $\mathcal S_B$, $\mathcal S_C$, and $\mathcal S_E$ be sets of physically realizable rollouts meeting the criteria for balance, precise contact, and desired contact effect (the outgoing shuttle motion). A joint solution lies in $\mathcal S_B\cap\mathcal S_C\cap\mathcal S_E$. Balance determines which contacts the robot can reach, while contact determines the outgoing shot. The coupling also works in reverse: rewarding a faster return can favor a swing that topples the robot. The prerequisite order---balance, then contact, then effect---relates the objectives; it does not prescribe a controller sequence or training curriculum.

\textbf{I. Solution space preservation.} If a balance reward restricts the robot to $\widehat{\mathcal S}_B\subset\mathcal S_B$ by prescribing a particular posture, it can discard viable returns in $\mathcal S_B\setminus\widehat{\mathcal S}_B$. Selecting one intercept in advance can discard useful swings in the same way. A lower objective should therefore specify the conditions needed for success and leave other choices open.

\textbf{II. Lower-level objective preservation.} A higher-objective surrogate should not reward an outcome reached by violating its prerequisites. We implement this as eligibility for credit: an unqualified contact cannot earn outgoing-shot credit, and a body state outside the validity envelope cannot earn strike-related credit at the relevant payment step. Reward eligibility leaves physically possible motion unrestricted.

\section{Task Objectives for Badminton Returns}
\label{sec:method}

We apply the two principles to a badminton return task. An incoming-flight distribution and a height interval $H$ define interception opportunities; desired outgoing motion or a court target defines the return. We train a separate policy for each shot specification. A \emph{receive} is one attempt to return an incoming shuttle, including a miss or fall. The mechanisms below describe the default receive configuration unless stated otherwise; the simulation experiments (Sec.~\ref{sec:exp-sim}) use earlier court-return configurations.

\subsection{Balance without a prescribed striking posture}

Let $z_r$, $\phi$, and $\theta$ denote root height, roll, and pitch. Write $S(x)=\min(1,\max(0,x))$ for saturation to the unit interval. The stability scores are
\begin{equation}
 \begin{aligned}
 b_h&=S(z_r/h_{\rm sat}),
 & b_o&=s(\phi)s(\theta),\\
 s(a)&=S\!\left(\frac{\rho_{\rm zero}-|a|}
                         {\rho_{\rm zero}-\rho_{\rm tol}}\right).
 \end{aligned}
 \label{eq:balance}
\end{equation}
Height earns full credit above $h_{\rm sat}$. Roll and pitch can each vary up to $\rho_{\rm tol}$ in magnitude before their scores decrease, reaching zero at $\rho_{\rm zero}>\rho_{\rm tol}$. Thus a range of lunges and reaches can earn the same stability reward. A low root height or excessive body tilt terminates a rollout. Body regularization discourages implausible motion (Sec.~\ref{sec:joint-optimization}). Ready-pose tracking applies during standing and recovery, not the strike.

\subsection{Precise contact as a single opportunity}

A time-indexed target fixes when and where the racket should arrive. Summing proximity over time instead pays for staying near the shuttle, even though only one encounter is needed. In a receive episode, let $W$ contain the physics samples before or at the latched hit for which the shuttle is descending through the height band $H=[h_{\min},h_{\max}]$. There is no horizontal-position filter. With shuttle position $p^b$ and racket sweet-spot position $p^s$, the best distance and its score for nonempty $W$ are
\begin{equation}
 d^*=\min_{i\in W}\|p_i^s-p_i^b\|_2,\quad
 f(d)=\exp\!\left(-\frac{\pos{d-r_{\rm sweet}}}{\ell_d}\right).
 \label{eq:bestapproach}
\end{equation}
Here $\pos{x}=\max(x,0)$, $r_{\rm sweet}$ is the radius for full approach credit, and $\ell_d$ is the fixed decay length of the distance kernel. Distance and filtered contact force are sampled at 200\,Hz, using pre-impact geometry and velocity on the contact substep. The opportunity ends at the latched hit, on descent below the band after an eligible sample, or on landing after such a sample. The unweighted approach reward is paid once, $r^{\rm app}_t=\chi_t f(d^*)$, at the corresponding control step; it is zero at other steps or if $W$ is empty. Termination alone does not settle the event. The payment uses the body-state gate
\begin{equation}
 \chi_t=\mathbf 1\{z_{r,t}\ge h_{\rm gate},\
                 \max(|\phi_t|,|\theta_t|)\le\rho_{\rm gate}\}.
 \label{eq:bodygate}
\end{equation}

Here $h_{\rm gate}$ is the minimum root height for event credit and $\rho_{\rm gate}$ the maximum absolute roll or pitch. The approach reward depends only on the minimum distance $d^*$ and is paid once, so spending longer near the shuttle adds no credit unless it improves that minimum. Even a miss can earn graded approach credit. Discounting can still favor an earlier hit, but the reward designates no particular intercept.

Actual contact has a separate criterion. The environment latches the first filtered racket--shuttle force sample exceeding the detection threshold $F_{\min}$ before landing in an active receive, with pre-impact height in $H$. The signed pre-impact position in the racket frame identifies the face. Let $t_h$ be the control step at which the hit is latched and $c$ indicate that it used the assigned face. The unweighted contact reward is $r^{\rm hit}_t=\mathbf 1\{t=t_h\}c\chi_t$, paid once at that step. A wrong-face hit can settle the approach and trigger recovery, but receives no contact credit.

\subsection{Contact effect conditioned on valid contact}

Let $t_o$ be the control step immediately following the latched hit. In the default receive configuration the outgoing term, before weighting, is
\begin{equation}
 r^{\rm out}_t=\mathbf 1\{t=t_o\}\,c\,\chi_t\,
 S\!\left(\frac{\|v_t^b\|}{v_{\rm sat}}\right)
 A(\alpha_t)E(\beta_t).
 \label{eq:outgoing}
\end{equation}
Here $v_{\rm sat}$ is the speed for full credit. The angles $\alpha_t$ and $\beta_t$ denote the outgoing velocity's azimuth relative to the forward court axis and elevation above the horizontal plane, respectively. The direction scores $A$ and $E$ give full credit within a court-forward azimuth cone and an elevation interval, respectively, and taper linearly to zero at their outer limits. Both refer to the shuttle velocity, leaving the swing that produces it open. Earlier court-return configurations additionally shaped net-crossing height and planar distance to a landing region after contact; the current default scores speed and direction. The gate checks body state at payment; balance is evaluated throughout the attempt to account for later falls.

\subsection{Joint optimization and motion style}
\label{sec:joint-optimization}

We optimize the discounted return with PPO~\citep{schulman2017ppo}. For control interval $\Delta t$, the reward has the form
\begin{equation}
 r_t=\sum_{k\in\{\mathrm{app,hit,out}\}}w_k r^k_t
       +\Delta t\big(r_t^{\rm body}+r_t^{\rm ready}+\lambda r_t^{\rm AMP}\big).
 \label{eq:reward}
\end{equation}
The weights $w_k$ scale one-time event payments. The body term $r_t^{\rm body}$ combines the height and orientation scores with penalties for joint-limit violations, racket support, foot slip and tilt, excessive joint speed, abrupt action changes, and arm-angle excursions. The ready term $r_t^{\rm ready}$ tracks the ready pose during standing and recovery and rewards post-hit recovery of position and heading. These terms are integrated over control steps. With standard AMP~\citep{peng2021amp}, a discriminator compares short root-and-joint motion histories with retargeted human clips, adding a soft preference for \emph{how} the task is executed. The coefficient $\lambda$ sets its strength and is zero for task-only policies. Reference clips match the receive type (forehand or backhand). Style rewards apply during a receive and stop at recovery.

\textbf{State-driven timing.} The actor observes neither time-to-hit nor progress through a reference stroke. Shuttle height, descent, and contact determine reward events; the actor chooses when to move from its observations. Sensor timestamps, observation history, and a post-hit recovery delay support estimation and recovery without prescribing swing timing.

\section{Training and Deployment}
\label{sec:deployment}

Figure~\ref{fig:system_overview} follows a receive from simulation to execution on the Booster T1. Motion capture provides a common court frame for offline workspace and flight modeling and online robot and shuttle localization. Appendices~\ref{app:racket}--\ref{app:training} detail the reference simulation and training configuration; Appendices~\ref{sec:deploy-pose}--\ref{sec:deploy-tracker} describe the hardware interface and online tracking.

\begin{figure*}[!t]
\centering
\includegraphics[width=0.92\textwidth]{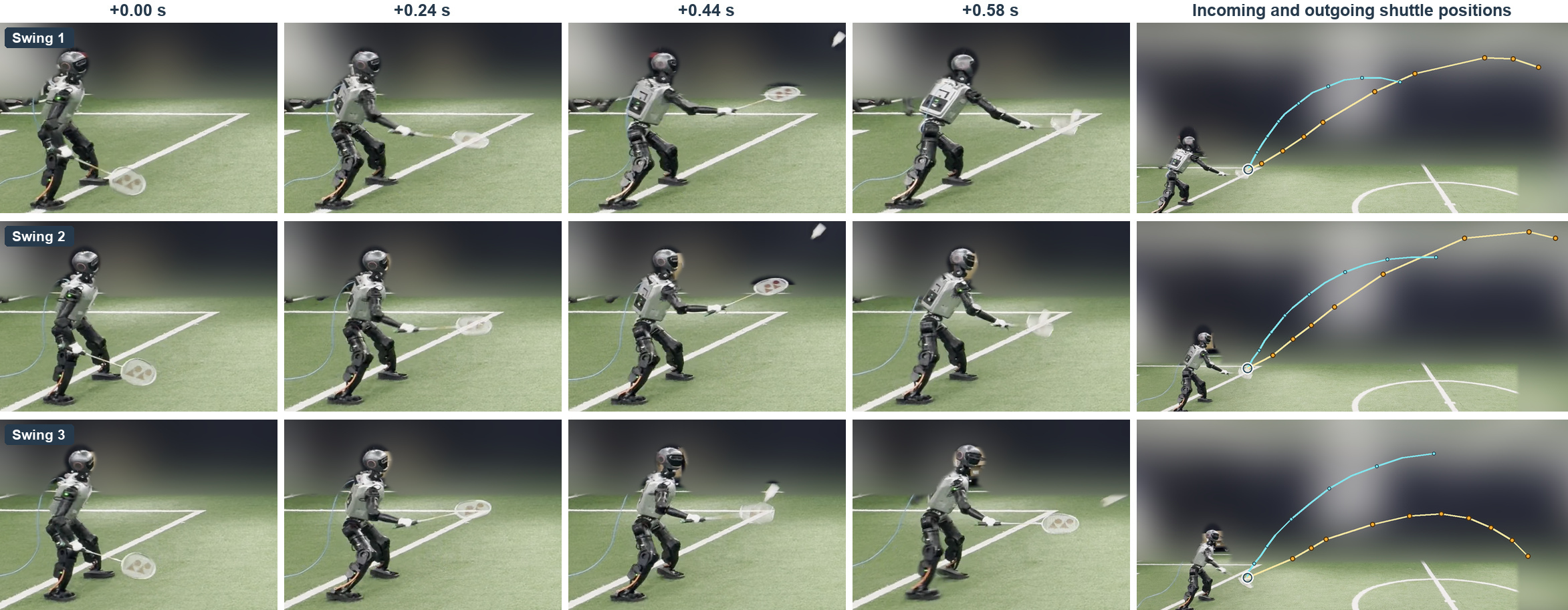}
\caption{Three consecutive T1 returns during a human rally. Times are relative to each row's first frame. White rings mark apparent racket--shuttle encounters; cyan and amber traces show incoming and outgoing shuttle positions. Backgrounds are blurred.}
\label{fig:skill_demonstration}
\end{figure*}

\textbf{From measurements to training tasks.} We measure the usable volume of the motion-capture room and characterize position noise from capture residuals. We model shuttle deceleration between contacts with quadratic drag~\citep{cohen2015physics}:
\begin{equation}
 \dot p^b=v^b,\qquad \dot v^b=g-(k/m)\|v^b\|v^b,
 \label{eq:drag}
\end{equation}
where $g$ is gravity, $m$ is shuttle mass, and $k$ is the quadratic drag coefficient. The task generator uses this model (validated in Sec.~\ref{sec:flight-validation}) to launch shuttles through the receiving area. A sampled point and time specify the \emph{feed}, never a required actor intercept. Readiness scenarios place the shuttle on the floor, carry it, or send it outside the receiving area. Only an incoming receive enables strike rewards. For resting and carried shuttles, measured position residuals perturb the simulated observations without changing physical motion.

\textbf{Learning the strike.} Isaac Lab~\citep{mittal2025isaaclab} models the T1's fixed GR-020 racket mount, added mass and inertia, and face collisions. Simulator states and events determine task rewards (Sec.~\ref{sec:method}). Deployment transfers only the trained actor and observation normalizer; reward calculations and the discriminator remain in simulation.

\textbf{Policy observation.} The tracked robot pose is transformed to the trunk frame. The actor receives the following observation at 50\,Hz:
\begin{equation}
\begin{aligned}
\mathbf{o}_t=\big[&
\psi_t,\,
\mathbf{p}^{\mathrm{root}}_t-\mathbf{p}_{\mathrm{fix}},\,
\mathbf{p}^{b}_{t-4:t},\,
\boldsymbol{\omega}^{B}_t,\,
\mathbf{g}^{B}_t,\\
&\mathbf{q}_t-\mathbf{q}_0,\,
\dot{\mathbf{q}}_t,\,
\mathbf{a}_{t-1}\big]\in\mathbb{R}^{94}.
\end{aligned}
\label{eq:deployment-observation}
\end{equation}
Here $\psi_t$ encodes heading, $\mathbf{p}_{\mathrm{fix}}=(0,0,0.7)\,\mathrm{m}$ is the position reference, $\boldsymbol{\omega}^{B}_t$ and $\mathbf{g}^{B}_t$ are body-frame angular velocity and projected gravity, and $\mathbf{a}_{t-1}$ is the previous raw action. Five court-frame shuttle positions, ordered oldest to newest, span 80\,ms of uninterrupted policy updates.

\textbf{Causal timing and tracking.} Reception and fitting run asynchronously. The tracker rejects duplicate and out-of-order samples; each query uses only measurements received by the query time. Let $t_m$ and $\mathbf{p}_m$ denote the time and position of the latest accepted measurement, with age $\delta=t-t_m$. For $\delta\leq20\,\mathrm{ms}$, the tracker supplies $\mathbf{p}_m$. During confirmed flight, if $\delta>20\,\mathrm{ms}$, the tracker extrapolates from the latest measurement using a fitted curve $\mathbf{F}$:
\begin{equation}
\begin{aligned}
\mathbf{p}^{b}(t)&=\mathbf{p}_m+\mathbf{F}(t_m+\bar{\delta})-\mathbf{F}(t_m),\\
\bar{\delta}&=\min(\delta,\,0.35\,\mathrm{s}).
\end{aligned}
\label{eq:shuttle-extrapolation}
\end{equation}
The forecast is anchored at the last measured position; beyond 350\,ms, the tracker holds the predicted endpoint. Ballistic, damped-motion, and stationary fallbacks cover unsupported fits and other motion states.

\section{Preliminary Results}
\label{sec:experiments}

\subsection{Learning badminton strokes in simulation}
\label{sec:exp-sim}

We evaluated five separately trained Booster T1 policies under the court-return configurations: clear, drop, and lift with task rewards alone, and clear and lift with an additional AMP reward. Clear and drop share a rear-court feed but request different landing regions: a deep return for clear and a short return for drop. Lift takes a frontcourt feed at a different interception height and targets the backcourt. Each receive counts as one attempt, including misses and falls.

\begin{table}[!htbp]
\centering
\caption{T1 court-return policies. Hit, return, and target are percentages of all attempts: racket contact, net clearance with an in-court landing, and a valid return to the requested region, respectively. $e_{\mathrm{land}}$ is the mean planar distance from the landing point to the target region, averaged over observed post-hit landings for clear and valid returns for drop and lift.}
\label{tab:skills}
\begin{tabular*}{\columnwidth}{@{\extracolsep{\fill}}llrrrr@{}}
\toprule
Shot & AMP & Hit & Return & Target & $e_{\mathrm{land}}$ (m)\\
\midrule
Clear & No  & 99.92 & 99.85 & 79.88 & 0.037\\
Drop  & No  & 99.97 & 91.81 & 82.23 & 0.005\\
Lift  & No  & 99.80 & 89.08 & 64.65 & 0.172\\
\midrule
Clear & Yes & 99.95 & 99.90 & 82.48 & 0.036\\
Lift  & Yes & 99.82 & 96.86 & 56.24 & 0.182\\
\bottomrule
\end{tabular*}
\end{table}

\textbf{Reliable contact across strokes.} Task-only policies hit at least 99.80\% of feeds, with clear and drop achieving different placements from the same feed distribution (Table~\ref{tab:skills}). Across 122,880 attempts, task-only clear combined contact with no fall or excessive-tilt termination in 99.84\% of cases.

\textbf{Style and contact with a motion prior.} On 192 paired clear feeds, four-frame AMP motions were closer to their nearest references than task-only motions (mean normalized distance 0.955 versus 1.305), but AMP hit fewer feeds: 185 versus 191. In the court-return evaluation, AMP clear combined contact with no fall or excessive-tilt termination on 99.91\% of 122,880 attempts. For lift, AMP increased in-court returns but reduced target-region success (Table~\ref{tab:skills}). Training feeds and body regularization also differed, so AMP's isolated contribution remains unresolved.

\subsection{Validation of the shuttle flight model}
\label{sec:flight-validation}

To check the dynamics used to generate incoming shuttles, we compared gravity alone with two versions of the quadratic-drag model in Eq.~\eqref{eq:drag}: the coefficient used in simulation and a coefficient refitted to measured flights. Of 429 flight segments reviewed from one throwing session, 297 passed filters on duration, sample count, displacement, and observation gaps. The first 238 tracks were used for fitting and the final 59 for validation. For each model, initial velocity was fitted to each complete validation track. The error therefore measures fit to a complete trajectory.

\begin{table}[!b]
\centering
\caption{Distribution of per-track position RMSE (cm) on 59 held-out flights. P90 is the 90th percentile across tracks.}
\label{tab:physics}
\begin{tabular*}{\columnwidth}{@{\extracolsep{\fill}}lrr@{}}
\toprule
Flight model & Median & P90\\
\midrule
Gravity alone         & 37.12 & 45.47\\
Quadratic drag, as used & 3.19  & 4.44\\
Quadratic drag, refitted & 3.15 & 4.45\\
\bottomrule
\end{tabular*}
\end{table}

Adding drag reduced median RMSE by 91.4\% (Table~\ref{tab:physics}). Refitting changed the median by only 0.04\,cm and did not improve the 90th percentile. We thus retained the simulation coefficient for feed generation.

\subsection{Offline shuttle tracking under occlusion}
\label{sec:tracking-evaluation}

We replayed an 80.06\,s motion-capture recording (5,880 measurements) at a 50\,Hz control query rate, withholding samples from the tracker to create occlusions. To isolate gaps during flight, we masked observations starting 0.25\,s after takeoff in eight annotated flights longer than 0.65\,s. A second protocol applied 40 masks at two-second intervals across the full recording, irrespective of motion state. The tracker could use only unmasked measurements received by the query time. We scored queries with both an available estimate and a reference position interpolated between original measurements at most 30\,ms apart. Reference positions come from the same capture stream, and successive queries are correlated.

\begin{table}[t]
\centering
\caption{Offline reconstruction during masked observations. Gap denotes mask duration (ms), errors are in cm, and $N_q$ is the scored query count.}
\label{tab:tracking}
\begin{tabular*}{\columnwidth}{@{\extracolsep{\fill}}lrrrr@{}}
\toprule
Mask scope & Gap & $N_q$ & Median & P95\\
\midrule
Within flight  & 100 &  40 & 1.37 & 10.42\\
Within flight  & 300 & 116 & 2.88 & 10.22\\
Within flight  & 350 & 132 & 3.49 & 13.68\\
Full recording & 300 & 239 & 0.13 & 174.37\\
\bottomrule
\end{tabular*}
\end{table}

Within flight, the median error increased from 1.37 to 3.49\,cm as the gap grew from 100 to 350\,ms (Table~\ref{tab:tracking}). The full-recording result at 300\,ms had a much smaller median but a 1.74\,m 95th-percentile error. In the worst case (3.49\,m), the tracker classified the shuttle as carried and held its last forecast endpoint; the latest accepted measurement was already 403\,ms old. The short-gap flight results apply to occlusions within established flight segments. Across the full recording, a low median can mask large errors during state transitions or gaps in accepted measurements. A separate paired replay at incoming crossings (Appendix~\ref{sec:deploy-replay}) compares the tracker with hold and constant-velocity baselines. At a 100\,ms gap, the tracker reduced median error from 12.43\,cm (constant velocity) to 5.59\,cm over 84 feeds.

\subsection{Striking on the physical humanoid}
\label{sec:exp-real}

\textbf{Physical execution.} Figure~\ref{fig:skill_demonstration} shows three consecutive T1 returns from a balanced ready stance. The racket meets the descending shuttle, whose measured path reverses near the racket face.

\textbf{Scoring protocol.} A feed crosses $x=0$ toward the robot above 0.25\,m. We seek a reversal within 1.20\,s at $x<-0.45$\,m above 0.14\,m, excluding candidates preceded by a sample below 0.12\,m. Velocity is fitted to the first qualifying forward segment within 0.48\,s of reversal, using at least three samples over 25--85\,ms. Its magnitude gives speed; $\operatorname{atan2}(|v_y|,v_x)$ gives horizontal deviation from the forward court axis. Elevation and crossing height are descriptive, not qualifying criteria.

\textbf{Outgoing flight.} Across 27 hardware sessions with one deployed policy, 54 of 84 identified feeds (64.3\%) produced outgoing flight at 3--35\,m/s with a horizontal deviation of at most $45^\circ$ from the forward court axis. With a minimum speed of 5\,m/s and a maximum deviation of $30^\circ$, 48 of the same 84 feeds qualified (57.1\%; Table~\ref{tab:transfer}). Of the 54 qualifying shots, 50 were observed crossing $x=0$ on the outgoing path; 32 of those 50 crossed above the modeled net height at their lateral crossing position.

\begin{table}[t]
\centering
\caption{Physical T1 outgoing flight across 27 sessions and 84 identified feeds. Speed and angle statistics give median (range) for the 54 shots meeting the broader criteria.}
\label{tab:transfer}
\begin{tabular*}{\columnwidth}{@{\extracolsep{\fill}}lrrr@{}}
\toprule
Speed (m/s) & Max. deviation & Shots & Rate (\%)\\
\midrule
3--35 & $45^\circ$ & 54/84 & 64.3\\
5--35 & $30^\circ$ & 48/84 & 57.1\\
\bottomrule
\end{tabular*}
\smallskip

\begin{tabular*}{\columnwidth}{@{\extracolsep{\fill}}lr@{}}
\toprule
\multicolumn{2}{@{}l}{\textbf{Flight of 54 shots meeting the broader criteria}}\\
\midrule
Speed (m/s) & 12.48 (3.14--19.31)\\
Horizontal deviation ($^\circ$) & 11.52 (0.23--41.92)\\
Elevation ($^\circ$) & 36.3 ($-23.1$--57.4)\\
\bottomrule
\end{tabular*}
\end{table}

\section{Conclusion and Future Work}
\label{sec:conclusion}

FreeStrike jointly trains balance, contact, and shot control through compatible task objectives, leaving the racket--shuttle encounter open within a flight window and conditioning strike-related credit on its prerequisites. Preliminary results demonstrate stable hits and targeted returns in simulation; on hardware, 54 of 84 identified feeds met the outgoing speed and direction criteria.

In our planned evaluation, we will test Principle I against a designated-strike-point variant under otherwise matched conditions, using multiple training seeds and common evaluation feeds. Separate and combined ablations of the assigned-face requirement and body-state gate will test Principle II. Comparisons will use the existing task metrics and report effect sizes and uncertainty. On hardware, each feed will be scored jointly for balance, contact, outgoing flight, net clearance, and landing, with failures and missing measurements \mbox{retained explicitly}.

\section*{Acknowledgment}
\addcontentsline{toc}{section}{Acknowledgment}

We thank Booster Robotics Technology Co., Ltd. for providing the robot and experimental space.

\begingroup
  \renewcommand{\bibfont}{\small\raggedright}
  \setlength{\bibsep}{2pt plus 0.5pt minus 1pt}
  \bibliographystyle{plainnat}
  \bibliography{references}

@article{mittal2025isaaclab,
  author={Mayank Mittal and Pascal Roth and James Tigue and Antoine Richard and Octi Zhang and others},
  title={{Isaac Lab}: A {GPU}-Accelerated Simulation Framework for Multi-Modal Robot Learning},
  journal={arXiv preprint arXiv:2511.04831},
  year={2025}
}

@article{cooke1999shuttlecock,
  author={Alison J. Cooke},
  title={Shuttlecock aerodynamics},
  journal={Sports Engineering},
  volume={2},
  number={2},
  pages={85--96},
  year={1999},
  doi={10.1046/j.1460-2687.1999.00023.x}
}

@article{chan2012badminton,
  author={Chak Man Chan and Jenn Stroud Rossmann},
  title={Badminton shuttlecock aerodynamics: synthesizing experiment and theory},
  journal={Sports Engineering},
  volume={15},
  number={2},
  pages={61--71},
  year={2012},
  doi={10.1007/s12283-012-0086-7}
}

@article{radosavovic2024locomotion,
  author={Ilija Radosavovic and Tete Xiao and Bike Zhang and Trevor Darrell and Jitendra Malik and Koushil Sreenath},
  title={Real-world humanoid locomotion with reinforcement learning},
  journal={Science Robotics},
  volume={9},
  number={89},
  pages={eadi9579},
  year={2024},
  doi={10.1126/scirobotics.adi9579}
}

@article{ma2025badminton,
  author={Yuntao Ma and Andrei Cramariuc and Farbod Farshidian and Marco Hutter},
  title={Learning coordinated badminton skills for legged manipulators},
  journal={Science Robotics},
  volume={10},
  number={102},
  pages={eadu3922},
  year={2025},
  doi={10.1126/scirobotics.adu3922}
}

@article{liu2026annealed,
  author={Chenhao Liu and Leyun Jiang and Ningyuan Tian and Yibo Wang and Kairan Yao and Jinchen Fu and Xiaoyu Ren},
  title={Humanoid whole-body badminton via an annealed reinforcement learning curriculum},
  journal={arXiv preprint arXiv:2511.11218v4},
  year={2026}
}

@article{liu2026beyond,
  author={Chenhao Liu and Ningyuan Tian and Leyun Jiang and Kairan Yao and Jincheng Fu and Yu Zhang and Xiaoyu Ren},
  title={Beyond hitting: Learning diverse humanoid badminton skills with targeted return control},
  journal={arXiv preprint arXiv:2612.03794},
  year={2026}
}

@inproceedings{hu2026pace,
  author={Muqun Hu and Wenxi Chen and Wenjing Li and Falak Mandali and Zijian He and Renhong Zhang and Praveen Krisna and Katherine Christian and Leo Benaharon and Dizhi Ma and Karthik Ramani and Yan Gu},
  title={{PACE}: Physics augmentation for coordinated end-to-end reinforcement learning toward versatile humanoid table tennis},
  booktitle={IEEE International Conference on Robotics and Automation (ICRA)},
  pages={5597--5604},
  year={2026},
  doi={10.1109/ICRA57385.2026.11696333}
}

@article{chen2026humanlike,
  author={Yeke Chen and Shihao Dong and Xiaoyu Ji and Jingkai Sun and Zeren Luo and Liu Zhao and Jiahui Zhang and Wanyue Li and Ji Ma and Bowen Xu and Yimin Han and Xuanyi Li and Yudong Zhao and Liyun Li and Peng Lu},
  title={Learning human-like badminton skills for humanoid robots},
  journal={arXiv preprint arXiv:2602.08370v2},
  year={2026}
}

@inproceedings{cui2026dynamic,
  author={Jingzhi Cui and Zhexiong Wang and Bangjie Xu and Pengyu Zhao and Youyuan Li and Zhi Su and Peng Ren and Mengdi Xu and Chao Yu and Yi Wu and Luyang Wang and Zhongyu Li},
  title={Humanoid badminton: Learning dynamic racket skills from limited human motion data},
  booktitle={Conference on Robot Learning (CoRL)},
  year={2026}
}

@inproceedings{su2026hitter,
  author={Zhi Su and Bike Zhang and Nima Rahmanian and Yuman Gao and Qiayuan Liao and Caitlin Regan and Koushil Sreenath and S. Shankar Sastry},
  title={{HITTER}: A humanoid table tennis robot via hierarchical planning and learning},
  booktitle={IEEE International Conference on Robotics and Automation (ICRA)},
  pages={15804--15811},
  year={2026},
  doi={10.1109/ICRA57385.2026.11696174}
}

@article{ren2026smash,
  author={Junli Ren and Yinghui Li and Kai Zhang and Penglin Fu and Haoran Jiang and Yixuan Pan and Guangjun Zeng and Tao Huang and Weizhong Guo and Peng Lu and Tianyu Li and Jingbo Wang and Li Chen and Hongyang Li and Ping Luo},
  title={{SMASH}: Mastering scalable whole-body skills for humanoid ping-pong with egocentric vision},
  journal={IEEE Transactions on Robotics},
  volume={42},
  pages={4381--4399},
  year={2026},
  doi={10.1109/TRO.2026.3734282}
}

@article{dong2026player,
  author={Fanrong Dong and Ziyi Sun and Ziqi Han and Junhan Sun and Lei Ye and Zetong Jing and Hao Zhao and Shaoxun Liu and Rongrong Wang},
  title={From hitter to player: Separating motor execution and strategy in competitive humanoid table tennis},
  journal={arXiv preprint arXiv:2610.14067},
  year={2026}
}

@inproceedings{zhang2026latent,
  author={Zhikai Zhang and Haofei Lu and Yunrui Lian and Ziqing Chen and Yun Liu and Chenghuai Lin and Han Xue and Zicheng Zeng and Zekun Qi and Shaolin Zheng and Qing Luan and Jingbo Wang and Junliang Xing and He Wang and Li Yi},
  title={Learning athletic humanoid tennis skills from imperfect human motion data},
  booktitle={IEEE/RSJ International Conference on Intelligent Robots and Systems (IROS)},
  pages={905--912},
  year={2026},
  doi={10.1109/IROS61738.2026.11776936}
}

@article{tian2026athlete,
  author={Zhihao Tian and Zifan Wang and Enzheng Zhu and Xun Yang and Jialong Qin and Mengbo Wang and Junwei Liang},
  title={{ATHLETE}: Learning reactive humanoid tennis via trajectory-guided motion matching},
  journal={arXiv preprint arXiv:2610.13572},
  year={2026}
}

@article{ren2026point,
  author={Yiming Ren and Yichuan Yu and Aoru Xue and Yujing Sun and Zhenxuan Wu and Gang Wang and Wenhan Liu and Feixiang Lu and Zhouye Chen and Yuexin Ma},
  title={{POINT}: Robust humanoid tennis on real-world courts with single-view perception},
  journal={arXiv preprint arXiv:2611.36413},
  year={2026}
}

@article{peng2021amp,
  author={Xue Bin Peng and Ze Ma and Pieter Abbeel and Sergey Levine and Angjoo Kanazawa},
  title={{AMP}: Adversarial motion priors for stylized physics-based character control},
  journal={ACM Transactions on Graphics},
  volume={40},
  number={4},
  pages={144:1--144:20},
  year={2021},
  doi={10.1145/3450626.3459670}
}

@article{schulman2017ppo,
  author={John Schulman and Filip Wolski and Prafulla Dhariwal and Alec Radford and Oleg Klimov},
  title={Proximal policy optimization algorithms},
  journal={arXiv preprint arXiv:1707.06347},
  year={2017}
}

@article{cohen2015physics,
  author={Caroline Cohen and Darbois Texier, Baptiste and David Qu{\'e}r{\'e} and Christophe Clanet},
  title={The physics of badminton},
  journal={New Journal of Physics},
  volume={17},
  number={6},
  pages={063001},
  year={2015},
  doi={10.1088/1367-2630/17/6/063001}
}

@article{wang2026soccer,
  author={Yushi Wang and Changsheng Luo and Penghui Chen and Jianran Liu and Weijian Sun and Tong Guo and Kechang Yang and Biao Hu and Yangang Zhang and Mingguo Zhao},
  title={Learning vision-driven reactive soccer skills for humanoid robots},
  journal={Science Robotics},
  volume={11},
  number={117},
  pages={eaed1152},
  year={2026},
  doi={10.1126/scirobotics.aed1152}
}
\endgroup

\onecolumn
\raggedbottom
\appendices
\numberwithin{equation}{section}
\numberwithin{table}{section}
\numberwithin{figure}{section}

\section*{Appendices}
\phantomsection
\addcontentsline{toc}{section}{Appendices}
\noindent
Appendices~\ref{app:racket}--\ref{app:training} describe the Booster T1
simulation and training pipeline. The earlier court-return experiments and
the motion-capture deployment use slightly different observation
specifications. The simulation appendices describe the reference
configuration with the deployment observation specification unless noted
otherwise. Appendices~\ref{sec:deploy-pose}--\ref{sec:deploy-replay}
document the hardware interface, shuttle tracking, and the paired
measurement-gap replay.

\section{Racket and Hand-Mount Modeling}
\label{app:racket}

\paragraph{Measurements and geometry.}
We measured a strung Yonex GR-020 with its grip wrap installed. The
racket was 665\,mm long and weighed 100\,g (96\,g unstrung). Its measured
balance point was 300\,mm from the handle butt. The head measured
243\,mm along the outer centerline and 226\,mm along the inner
centerline. At 25, 50, and 75\% of the outer head length measured from
the shaft side, the outer/inner widths were 188/170, 200/183, and
167/152\,mm, respectively. The shaft was 265\,mm long and 7\,mm in
diameter; the handle was 157\,mm long with an eight-sided cross
section. The visual mesh follows these profiles. Frame thickness was
approximated using the shaft diameter, and the visual handle was
constructed from the measured flat edges and chamfers.

\paragraph{Hand-to-racket transform.}
The T1 training URDF attaches the racket rigidly to the right-hand
link. In the right-hand link frame the fixed joint is at
$(0,-0.220,0)$\,m with URDF roll, pitch, and yaw
$(0.7854,1.5700,0)$\,rad. This is the modeled mounting transform, not
an estimate of how the racket moves within the physical mount. The
racket mesh origin is at the handle butt; the racket link origin is at
the grip, 100\,mm along the racket's local $+z$ axis from the butt.
The training asset represents the interface through the fixed joint
and an existing right-hand link; it has no independently articulated
mount or separately modeled mount compliance. The URDF right-hand
link has a nominal mass of 235.214\,g.

\paragraph{Mass and contact geometry.}
The model assigns the measured total mass to the handle, shaft, bare
frame, and strings (Table~\ref{tab:racket-inertias}). Component
centers of mass and inertias were estimated from simplified
geometry. In particular, the handle center of mass was inferred
from the whole-racket balance measurement, not measured separately.
The string mass is placed on the fixed sweet-spot link, with its
inertia centered near the middle of the stringbed.

\begin{table}[htbp]
\centering
\small
\caption{Nominal racket inertial parameters in the training URDF.
The $z$ origins are expressed relative to the grip. Principal
moments about the component center of mass are in
$10^{-6}\,\mathrm{kg\,m^2}$. The reported off-diagonal terms are zero.}
\label{tab:racket-inertias}
\begin{tabular}{lrrrrr}
\toprule
Component & Mass (g) & $z$ (mm) & $I_{xx}$ & $I_{yy}$ & $I_{zz}$ \\
\midrule
Handle     & 40 & $-33.590$ & 78.092 & 77.473 & 2.932 \\
Shaft      & 20 & 189.500 & 117.103 & 117.103 & 0.123 \\
Bare frame & 36 & 438.538 & 420.551 & 245.683 & 175.162 \\
Strings    &  4 & 441.560 & 21.671 & 12.911 & 8.763 \\
\bottomrule
\end{tabular}
\end{table}

The stringbed collider is a $2\times140\times200$\,mm box in local
$(x,y,z)$, centered at $(0,0,443.5)$\,mm. Individual strings are
not resolved. The sweet spot used for proximity scoring is a
separate kinematic reference at $(0,0,420)$\,mm. The signed local
$x$ coordinate of the pre-impact shuttle center identifies the
side of the racket; the collider itself does not use distinct
front- and back-face materials. Its configured static and dynamic
frictions are 0.20 and 0.15, with restitution 0.75 and
average-friction/max-restitution combine modes. The restitution is
a simulation setting, not an experimentally identified coefficient
for the mounted racket.

\section{Shuttle Flight Model and Parameter Identification}
\label{app:shuttle}

\paragraph{Free flight.}
We model the shuttle as a point mass for translational flight using
isotropic quadratic drag \cite{cohen2015physics}. With field-frame
position $p$ and velocity $v$, the model is
\begin{equation}
  \dot p=v,\qquad m\dot v=m g-k\lVert v\rVert v,
  \qquad g=(0,0,-9.81)\,\mathrm{m\,s^{-2}} .
  \label{eq:app-flight}
\end{equation}
The nominal simulation uses $m=0.00519$\,kg and
$k=0.00110\,\mathrm{kg\,m^{-1}}$ ($k/m\approx0.212\,\mathrm{m^{-1}}$).
The task generator and the training environment share these
constants.

\paragraph{Rigid-body implementation.}
The shuttle has a 25\,mm radius spherical collision proxy and a
separate visual mesh. Isaac Lab's built-in gravity is disabled for
this object: at each physics step the environment applies the sum of
gravity and drag from Eq.~\eqref{eq:app-flight}. A torque aligns the
shuttle's orientation with the velocity direction in the simulator;
the configured gains are $2\times10^{-6}$ for alignment and
$2\times10^{-5}$ for angular damping in the alignment law, with a
0.10\,m/s speed threshold and a $2\times10^{-4}$\,N\,m torque cap.
Racket impact is handled by the physics engine rather than by
resetting the shuttle velocity to a scripted rebound. The sphere
has configured static/dynamic friction 0.60/0.40 and restitution
0.05 (average-friction/min-restitution combine modes).

\paragraph{Identification and validation.}
For validation, 429 segments from one throwing session
were screened for segment duration, sample count, displacement, and
observation gaps. The first 238 of the 297 retained segments were
used for fitting and the last 59 for validation. Each validation
track's initial velocity was fitted separately to its complete
trajectory. Median/P90 position RMSE across tracks was 37.12/45.47\,cm
for gravity alone, 3.19/4.44\,cm for the nominal quadratic-drag
coefficient, and 3.15/4.45\,cm for the refitted coefficient. The small
difference between the two quadratic models motivated retaining the
nominal value in the generator.

\section{Simulation Task Generator}
\label{app:generator}

The generator builds offline banks in a fixed field frame, with
$+x$ forward from the nominal robot position $(-2,0,0)$\,m and
$+z$ upward. The generation envelope is
$[-3,5.5]\times[-3,3]\times[0,3]$\,m.
At each environment reset, the simulator samples a category
according to configured weights and selects a row uniformly from its
bank. Table~\ref{tab:app-tasks} lists the four behavior classes.

\begin{table}[htbp]
\centering
\small
\caption{Simulation task classes and nominal mixture in the reference
T1 configuration. The incoming weight in this configuration is
assigned entirely to the right/forehand bank.}
\label{tab:app-tasks}
\begin{tabularx}{\linewidth}{@{}lp{0.31\linewidth}Xr@{}}
\toprule
Class & Shuttle motion & Desired robot behavior & Weight \\
\midrule
Stationary & Prescribed position at ground level & Maintain ready posture and remain still & 0.10 \\
Carried & Prescribed stationary or linear motion & Remain ready without swinging & 0.10 \\
Crossing & Dynamic lateral flight & Remain ready; no strike credit & 0.10 \\
Incoming & Dynamic receive flight & Strike, control outgoing flight, then recover & 0.70 \\
\bottomrule
\end{tabularx}
\end{table}

\paragraph{Supported shuttles.}
The stationary bank enumerates 5,246 locations at 0.10\,m XY
spacing. Its ground reference is at $z=0$; training presents
the collision-free replay object at the 25\,mm shuttle-center
height. The carried bank has 16,000 moving and 4,000 stationary
examples with initial heights in $[0,1.5]$\,m. Moving examples
use one of $\{0.25,0.5,1.0,1.5\}$\,m/s; motion is prescribed along
a straight line for 0.8\,s and checked against the field bounds.
Each bank stores a physical trajectory and a separate observation
trajectory. The latter includes empirical capture-residual blocks
at 20\,ms spacing; the runtime interpolates the stored positions.
The residuals were measured near the ground and their reuse for
carried trajectories is not a calibration of noise at hand height.

\paragraph{Crossing flights.}
The crossing bank contains 20,000 launch states. Its initial speed
bins are $[3,6]$, $[6,10]$, and $[10,15]$\,m/s, and launch heights
lie in $[0.3,2.5]$\,m. Candidates satisfy
$|v_y|\ge1.5|v_x|$ with $|v_y|>0$. A forward rollout to landing
rejects boundary violations and excludes flights through the
legacy low receive box
$[-1.6,-1.0]\times[-0.15,0.45]\times[0.35,0.55]$\,m with a
configured clearance margin.

\paragraph{Incoming flights.}
The incoming generator first chooses a target point, travel time,
and incoming horizontal bearing. It samples launch height in
$[0.5,1.8]$\,m and a forward launch-to-target offset in $[3,6.5]$\,m.
Four bearing bins across $\pm20^\circ$ about $-x$ and four time
bins across $[0.8,1.2]$\,s receive equal quotas. Since the drag
acceleration is parallel to velocity horizontally, the horizontal
direction is fixed by the launch and target positions. Shooting
therefore solves for only the initial horizontal speed and vertical
velocity. The solver integrates Eq.~\eqref{eq:app-flight} with
semi-implicit Euler at 5\,ms, uses a discrete endpoint Jacobian to
update the two unknowns, then refines them against the mean residual
of 5 and 2.5\,ms integrations. Both integrations must pass the
20\,mm endpoint tolerance, 3\,m apex limit, 30\,m/s initial speed
limit, descending-at-target condition, and continuation to an
in-bounds landing if the robot misses.

The left, middle, and right reference banks each contain 20,000
flights. At the nominal robot location, the three target boxes
share the same $x$ range ($-2$ to $-1$\,m) and height range
(0 to 1.5\,m). Their lateral ranges are $[0.5,1]$\,m,
$[-0.15,0.5]$\,m, and $[-1,-0.15]$\,m, respectively.
At reset the launch and sampled target are
translated horizontally with the robot's reset position without
rotating with its yaw or changing launch velocity. The target
and arrival time define feed generation only. Neither is an actor
observation or a required location or time for contact.

\section{Policy Observations, Actions, and Rewards}
\label{app:mdp}

\paragraph{Observation and action interfaces.}
Both actor and critic use the same ordered 94-dimensional
observation in the reference runner (Table~\ref{tab:app-obs}).
The field axes remain fixed across robot headings; subtracting an
environment origin removes the spacing between parallel replicas.
Five shuttle samples span 80\,ms at uninterrupted 50\,Hz control.
The input contains no explicit shuttle velocity, time to intercept,
racket pose, or reference-motion phase.

\begin{table}[htbp]
\centering
\small
\caption{Concatenation order of the reference T1 policy observation.}
\label{tab:app-obs}
\begin{tabularx}{\linewidth}{@{}lrX@{}}
\toprule
Field & Size & Definition \\
\midrule
Heading & 1 & Signed yaw from field $+x$, in radians \\
Root position & 3 & Field-frame position minus $(0,0,0.7)$\,m \\
Shuttle history & 15 & Five field-frame positions in meters, oldest first \\
Root angular velocity & 3 & Body-frame angular velocity, rad/s \\
Projected gravity & 3 & Unit gravity direction expressed in the body frame \\
Joint position & 23 & Joint angles relative to articulation defaults, rad \\
Joint velocity & 23 & Joint velocities relative to defaults, rad/s \\
Previous action & 23 & Previous raw normalized-space policy command \\
\bottomrule
\end{tabularx}
\end{table}

The actor outputs one position offset per actuated joint. With
raw action $a_j$, the target is
$q^{\mathrm{cmd}}_j=q^{\mathrm{default}}_j+s_j a_j$,
where $s_j=0.5\,\tau^{\mathrm{sim}}_{\max,j}/K_{p,j}$. The T1
asset uses delayed PD actuators, with delay settings of two to
eight actuator steps and nominal motor tuning of 4\,Hz natural
frequency and damping ratio 1.5. Joint defaults used for the action
offset are distinct from the ready joint targets used for reset and
standing rewards.

\paragraph{Contact event timing.}
One control step contains four 5\,ms physics substeps. The
environment records minimum racket sweet-spot distance only while
an active receive is descending through $[0.30,1.30]$\,m and
before or at the first latched hit. The racket contact sensor is
filtered to the shuttle. The first force sample above 1\,N latches
a hit when the pre-impact center is inside the height band and the
shuttle has not landed. Distance at impact uses
pre-impact positions and velocity, and the face uses the sign of
the pre-impact local $x$ coordinate. Right/forehand and left/backhand
require opposite signs; the middle class accepts either nonzero
sign.

Let $d^\star$ be the minimum eligible distance. The approach
score is $\exp(-[d^\star-0.10\,\mathrm{m}]_+/(1\,\mathrm{m}))$.
It pays once at the latch, or after a miss exits below the band
or lands if there was a valid sample. With no eligible sample
there is no approach payment. The qualified-hit bonus pays on the
latch control step; the outgoing score pays at the next control
step. The latter multiplies three factors: speed saturated at
5\,m/s, horizontal direction with full credit inside
$\pm30^\circ$ of field $+x$ and zero at $90^\circ$, and elevation
with full credit in $[0^\circ,40^\circ]$ and zero at
$-50^\circ$ and $90^\circ$. Angle ramps are linear between
full-credit and zero-credit bounds. All three event rewards
check root height $\ge0.50$\,m and individual absolute
roll and pitch $\le45^\circ$ at payment.

\begin{table}[htbp]
\centering
\small
\caption{Reward weights in the reference T1 environment.
A negative weight denotes a penalty.}
\label{tab:app-rewards}
\begin{tabularx}{\linewidth}{@{}lrX@{}}
\toprule
Term & Weight & Scoring or activation \\
\midrule
Root height & $1$ & Linear ramp up to full credit at 0.55\,m \\
Root orientation & $1$ & Product of separate roll and pitch ramps: full credit through $45^\circ$, zero at $90^\circ$ \\
Joint position limits & $-2$ & Excess beyond soft joint limits \\
Action rate & $-0.1$ & Squared change in consecutive raw policy means; zero on the first step \\
Applied torque limits & $-0.002$ & Applied-versus-computed effort penalty \\
Joint speed excess & $-2$ & Joint-specific speed bounds derived from backhand reference motions \\
Racket ground support & $-2$ & Force threshold 3\,N and scale 10\,N \\
Foot slip & $-1$ & Horizontal foot motion during ground support \\
Foot tilt & $-0.5$ & Grounded-foot tilt, scale $25^\circ$ \\
Left/right arm ranges & $-0.5/-2$ & Soft angular bounds, scale $30^\circ$ \\
Best approach & $3$ & One-shot distance score on the settled receive opportunity \\
Qualified contact & $1$ & On the control step of the first face-qualified hit \\
Outgoing velocity & $5$ & On the following step, conditional on face-qualified contact \\
Recovery & $1$ & Active starting 0.5\,s after any latched receive hit \\
Stand ready & $2$ & Active throughout non-receive episodes \\
\bottomrule
\end{tabularx}
\end{table}
\section{Simulation Events and Domain Randomization}
\label{app:randomization}

We distinguish variation in the sampled shuttle task from variation
in robot dynamics, the initial robot state, and the observations.
Task-bank selection samples the episode's physical shuttle scene.
Supported-shuttle measurement residuals then affect observations
without perturbing the physical path. The remaining events execute
at the times summarized in Table~\ref{tab:app-events}.

\begin{table}[htbp]
\centering
\small
\caption{Startup, reset, and within-episode events in the reference
T1 environment. Ranges are nominal configuration values.}
\label{tab:app-events}
\begin{tabularx}{\linewidth}{@{}lp{0.23\linewidth}>{\raggedright\arraybackslash}X@{}}
\toprule
When & Event & Sampling rule or value \\
\midrule
Startup & Body contact materials & Static friction $[0.6,1.3]$, dynamic friction $[0.5,1.1]$, restitution $[0,0.1]$, 64 material buckets; excludes the racket face link \\
Startup & Trunk center of mass & Add an offset in $[-0.025,0.025]$\,m on each axis \\
Startup & Link mass & Uniform scale in $[0.95,1.05]$; update inertia \\
Startup & Articulation default angles & Add offsets in $[-0.01,0.01]$\,rad \\
Reset & Root XY and yaw & Uniform disk of radius 2.0\,m centered at $(-2,0)$\,m; yaw uniform in $[-5^\circ,5^\circ]$ about field $+x$ \\
Reset & Root height and tilt & Add uniform offsets in $\pm0.010$\,m, $\pm1^\circ$ roll, and $\pm2.5^\circ$ pitch to the ready state \\
Reset & Joint state & Sample bounded per-joint deviations about ready pose; initialize the matching PD targets and zero the velocities \\
Reset & Shuttle state & Sample and load a trajectory or launch state from the assigned bank \\
Episode step & Non-receive push & At most once, with probability 0.25; horizontal velocity increment magnitude $[0.10,0.25]$\,m/s, scheduled at $[0.15,0.30]$\,s ($[0.15,0.20]$\,s for crossing flights) \\
\bottomrule
\end{tabularx}
\end{table}

\section{Motion Retargeting and Adversarial Motion Priors}
\label{app:retarget}

\paragraph{Source motion and skeleton morphing.}
The reference library begins as animated human badminton clips.
The project converts source FBX clips to BVH and loads the Bip01
skeleton hierarchy. It maps named source joints to T1 landmarks,
including the pelvis, limb joints, wrists, and foot landmarks.
A fixed basis transform puts source positions and orientations in
robot axes. Rotation offsets align selected segment frames, and
heel landmarks are constructed from the foot frames. After aligning
the source trajectory vertically with the ground, the T1
configuration scales keypoints by 0.65 about the pelvis before
morphing. The interaction-mesh stage adjusts the keypoints toward
T1 link lengths while preserving local spatial relationships through
Laplacian coordinates. The configuration uses a 6\,mm bone-length
tolerance and 20 morphing iterations.

\paragraph{Inverse kinematics and export.}
The second stage fits the T1 URDF to the morphed trajectory using
Pinocchio kinematics and a nonlinear program. The reference IK
configuration uses a five-frame window. Task terms track landmark
positions and selected orientations, including foot rotations;
joint differences across adjacent frames and changes in the root
translation correction are penalized. The root translation can
adjust to improve the fit, whereas the base orientation is held to
the reference under this configuration. The optimizer imposes
joint-angle bounds and ground inequalities at configured sample
points on the robot. Those inequalities do not ensure whole-body
collision avoidance or dynamically feasible contact. The
retargeter stores root translation, an $(x,y,z,w)$ root quaternion,
joint angles, and a sampling rate. The audited T1 files are at
50\,Hz.

\paragraph{Adversarial motion prior.}
For T1, each AMP frame concatenates body-frame root linear
and angular velocities and 23 joint positions and velocities,
giving 52 features. Velocities for references are computed from
the clip sequence and its sampling rate. Four successive frames
form a 208-dimensional discriminator input. Policy samples are
appended once per 20\,ms control step after physics; terminal
samples are captured before reset. Windows are normalized with
reference-transition means and standard deviations, flooring
each standard deviation at 0.05.

For a group discriminator $D_\phi$ and a normalized transition
$\xi_t$, we use a least-squares AMP objective \cite{peng2021amp}
with targets $+1$ for reference and $-1$ for policy samples.
The style density is
\[
r^{\mathrm{AMP}}_t =
\operatorname{clip}\bigl(1-\tfrac14(D_\phi(\xi_t)-1)^2,0,1\bigr).
\]
On eligible steps PPO receives the task reward plus
$0.02\lambda_{\mathrm{AMP}}r^{\mathrm{AMP}}_t$. The reference
configuration sets $\lambda_{\mathrm{AMP}}=1$; setting it to zero
removes the style contribution. Each discriminator has hidden
widths $(256,128)$ and learning rate $3\times10^{-5}$.
Training samples up to 256 eligible policy transitions per step,
retains eight rollouts, and updates each group with available
samples once per 16 PPO rollouts. The discriminator batch size
is 512 reference and 512 policy windows; normalized reference
features receive Gaussian noise of standard deviation 0.02.
The prior shapes the distribution of motions during receives without telling the actor when to swing or where to intercept.

\section{Training Recipe and Policy Export}
\label{app:training}

The simulation uses Isaac Lab with a floating-base Booster T1
articulation, self-collision enabled, and eight position and four
velocity solver iterations. Each simulation step is 5\,ms; actions
are updated every four simulation steps, at 50\,Hz. The reference
runner uses PPO \cite{schulman2017ppo}; its default settings are in
Table~\ref{tab:app-training}.

\begin{table}[htbp]
\centering
\small
\caption{Reference T1 environment and PPO runner settings.}
\label{tab:app-training}
\begin{tabularx}{\linewidth}{@{}lX@{}}
\toprule
Setting & Value \\
\midrule
Parallel environments & 4,096 \\
Rollout length & 24 control steps per environment per PPO update \\
Actor and critic & Separate $(512,256,128)$ MLPs with ELU and observation normalization \\
Policy exploration & Fixed Gaussian action standard deviation of 0.25 in the AMP-PPO implementation \\
Discount and GAE & $\gamma=0.995$, $\lambda_{\mathrm{GAE}}=0.95$ \\
PPO ratio clip; value loss & 0.2; coefficient 1.0 with value clipping \\
Entropy coefficient & 0.003 \\
Optimization & 5 epochs and 16 minibatches per rollout; gradient norm clipped at 1.0 \\
Learning rate & $10^{-3}$ initial; adaptive schedule with target KL 0.01 \\
Iteration cap and save interval & 50,000 and 1,000 PPO iterations, respectively \\
\bottomrule
\end{tabularx}
\end{table}

Deployment transfers the striking actor and its frozen observation
normalizer, without the critic or the AMP discriminator.
Appendix~\ref{sec:deploy-method} describes how the controller
constructs the actor input and maps the output to hardware commands.

\FloatBarrier
\section{Localizing the T1 in the Court}
\label{sec:deploy-pose}

FreeStrike chooses when and where to strike from the robot state and a short history of shuttle positions. On the Booster T1, these inputs must share the court frame used in training. Motion capture reports the pose of a rigid marker set. Recovering the trunk pose expected by the policy requires a fixed transformation between the marker set and the trunk.

The T1 carries a rigidly mounted GR-020 racket and faces the opponent along $+x$. The calibrated motion-capture frame coincides with the simulation court frame $W$.

\subsection{Relating the markers to the robot}

\begin{figure}[!htbp]
  \centering
  \begin{minipage}[c]{.297\linewidth}
    \centering\markerview{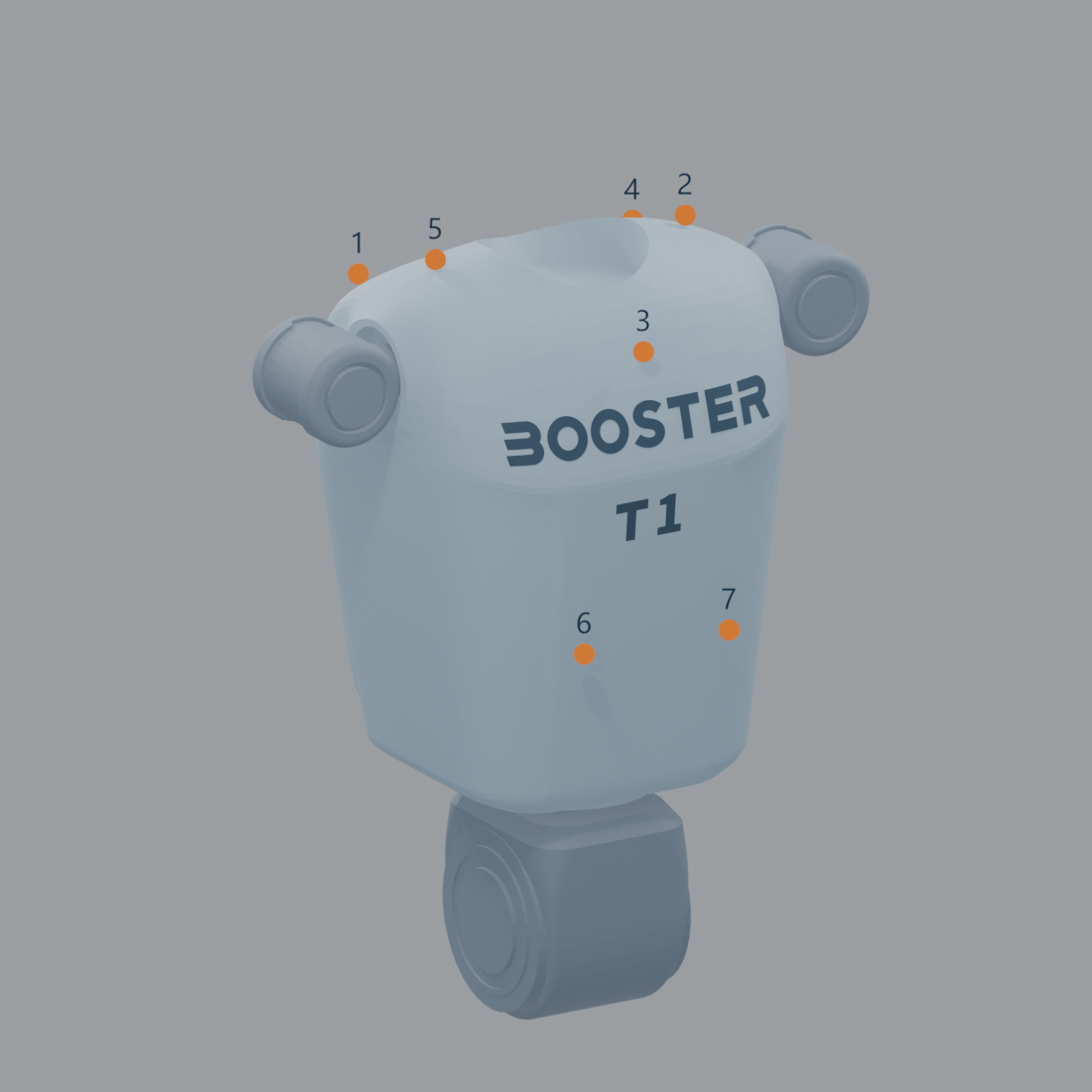}{1/358/239,2/692/180,3/645/317,4/629/185,5/436/225,6/586/622,7/732/598}
  \end{minipage}\hspace{.005\linewidth}%
  \begin{minipage}[c]{.297\linewidth}
    \centering\markerview{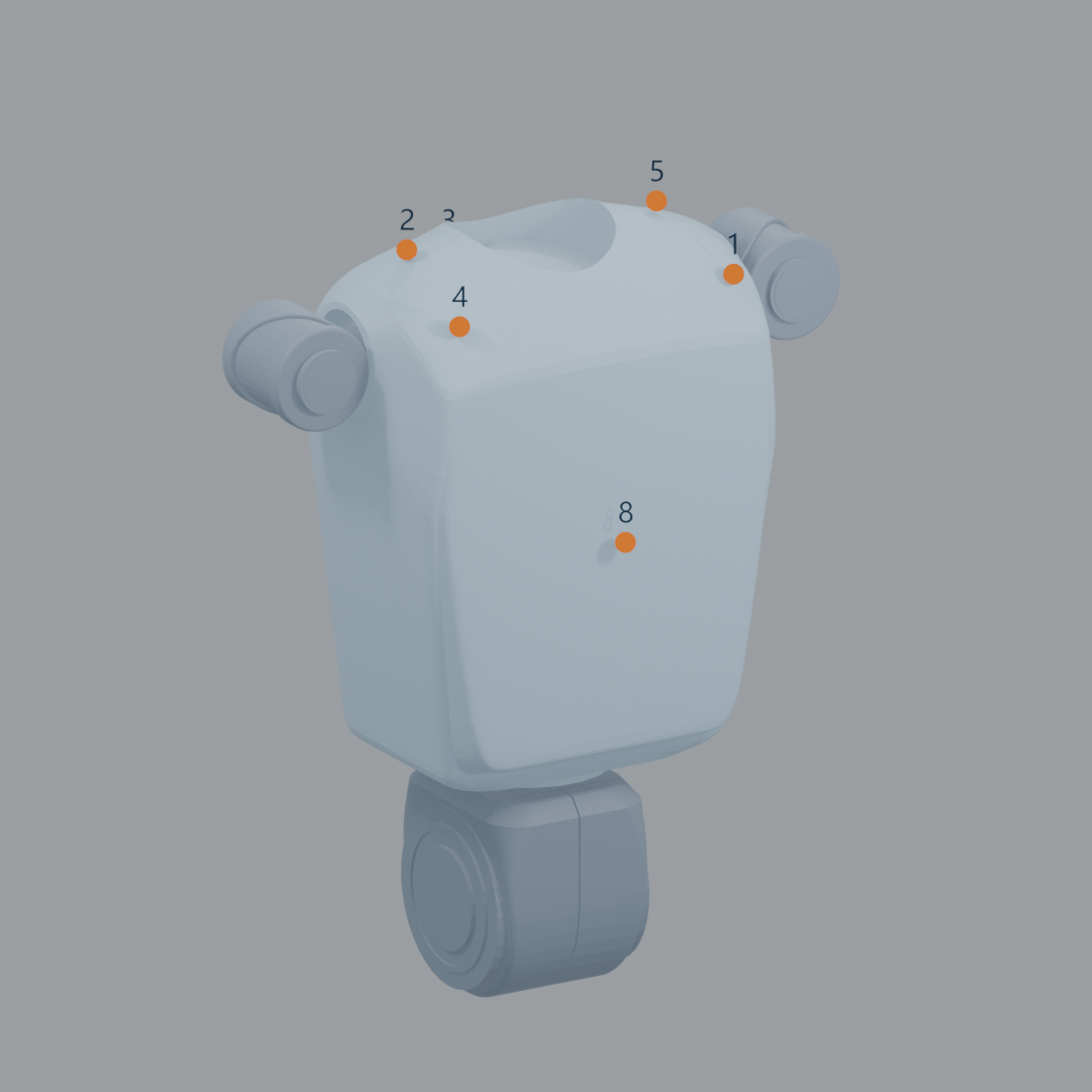}{1/736/239,2/407/215,4/460/292,5/658/165,8/627/509}
  \end{minipage}\hfill
  \begin{minipage}[c]{.38\linewidth}
    \centering\small
    \renewcommand{\arraystretch}{1.36}
    \setlength{\tabcolsep}{3pt}
    \begin{tabular*}{\linewidth}{@{\extracolsep{\fill}}rlrrr@{}}
    \toprule
    ID & Mounting site & $x_B$ & $y_B$ & $z_B$\\
    \midrule
    1 & Right shoulder, rear & $-14$ & $-90$ & 251\\
    2 & Left shoulder & 54 & 82 & 275\\
    3 & Front chest & 144 & 1 & 236\\
    4 & Left shoulder, rear & $-14$ & 89 & 251\\
    5 & Right shoulder & 52 & $-79$ & 276\\
    6 & Lower right chest & 161 & $-48$ & 70\\
    7 & Lower left chest & 160 & 47 & 68\\
    8 & Back & $-42$ & $-3$ & 115\\
    \bottomrule
    \end{tabular*}
  \end{minipage}
  \caption{Marker placement on the T1 trunk. Front and rear views show the initial alignment in Blender. The table gives the deployed marker centers in millimeters relative to the trunk origin. The axes $x_B$, $y_B$ and $z_B$ point forward, left and up, respectively.}
  \label{fig:deploy-markers}
\end{figure}

The eight markers in Fig.~\ref{fig:deploy-markers} move with the trunk. The origin and axes of the marker frame $M$ differ from those of the simulated trunk frame $B$. Let $T_{AB}=(R_{AB},\mathbf t_{AB})$ map coordinates from $B$ to $A$. A marker with fixed coordinates $\mathbf m_i$ in $M$ has trunk coordinates
\begin{equation}
 \mathbf b_i=R_{BM}\mathbf m_i+\mathbf t_{BM}.
 \label{eq:deploy-mount}
\end{equation}

A stationary capture provided the eight centers in the original marker frame. In Blender, the entire set was translated and rotated as one rigid object until the centers aligned visually with their mounting sites on the T1 mesh. This procedure preserves all pairwise distances but leaves uncertainty in the absolute mounting pose.

\subsection{Recovering trunk position and orientation}

At run time the optical system tracks the marker pattern. For corresponding centers $\mathbf y_i$ in court coordinates, the rigid-body constraint is
\begin{equation}
 \mathbf y_i \simeq R_{WM}\mathbf m_i+\mathbf t_{WM}.
 \label{eq:deploy-rigid}
\end{equation}
Three noncollinear correspondences determine the pose in ideal geometry. Two independent directions between markers and their cross product fix the rotation. Aligning the centroids gives $\mathbf t_{WM}=\bar{\mathbf y}-R_{WM}\bar{\mathbf m}$.

The optical system handles marker visibility and correspondence internally. It publishes one rigid-body pose $T_{WM}$ for the whole marker set.

The controller removes the mounting transform to obtain $T_{WB}=T_{WM}T_{BM}^{-1}$. In position and rotation components,
\begin{equation}
 \begin{aligned}
 R_{WB}&=R_{WM}R_{BM}^{\top},\\
 \mathbf p^{\rm root}&=\mathbf t_{WM}-R_{WB}\mathbf t_{BM}.
 \end{aligned}
 \label{eq:deploy-trunk}
\end{equation}
The deployed offset is $\mathbf t_{BM}\simeq(62.66,0.01,192.62)$\,mm. The unit quaternion of $R_{BM}$ in $(w,x,y,z)$ order is approximately $(0.99939,0.02600,0.02248,-0.00601)$. As the T1 leans or turns, the marker origin rotates about the trunk origin. Expressing the offset in court axes before subtraction prevents this relative motion from appearing as a translation of the trunk.

\subsection{Pose interruptions and changes of marker frame}

\textbf{Temporary loss.}
Startup waits up to eight seconds for a valid pose. Individual marker occlusions are transparent to the controller as long as the optical system supplies a pose. If the stream pauses with the subscriber active, the reader holds the last pose without an age limit. The next valid message updates both position and orientation through Eq.~\eqref{eq:deploy-trunk}. Motion during the gap is unobserved. A stopped or failed subscriber raises an error.

\textbf{Rebuilding the rigid body.}
Recreating a rigid body in the capture software can change its origin, axes and marker IDs even if all eight mounts remain fixed. Let $M'$ denote the new frame. For each of the $8!$ assignments $\pi$, offline registration aligns the new centers $\mathbf m'_i$ to the old ones by minimizing
\begin{equation}
 \sum_{i=1}^8\|R\mathbf m'_i+\mathbf t-\mathbf m_{\pi(i)}\|^2,\quad R\in SO(3).
\end{equation}
The best fit gives $T_{MM'}=(R,\mathbf t)$, which maps the new marker frame into the old one. The updated calibration is
\begin{equation}
 T_{BM'}=T_{BM}T_{MM'}.
 \label{eq:deploy-rebind}
\end{equation}
For the final frame change, the root-mean-square distance between matched centers was 0.54\,mm. This residual measures agreement between the two marker layouts. Any bias in the initial mounting calibration remains in the trunk pose.

\section{From Asynchronous Sensors to Joint Targets}
\label{sec:deploy-method}

A control step queries the shuttle at the current tick, then reads the latest joint and gyroscope data and the latest trunk pose under separate locks (Table~\ref{tab:deploy-msg}). Their timestamps can differ. Only the shuttle position is evaluated at the control time.

\begin{table}[!htbp]
\centering
  \caption{ROS 2 messages in the 50\,Hz striking loop. The first three rows are inputs.}
  \label{tab:deploy-msg}
  \small
  \renewcommand{\arraystretch}{1.23}
  \setlength{\tabcolsep}{3pt}
  \begin{tabularx}{\linewidth}{@{}llXX@{}}
  \toprule
  Topic & Message type & Data used & Treatment at a control step\\
  \midrule
  \texttt{/Tracker1/pose} & \texttt{PoseStamped} & Shuttle rigid-body position & Query the track at the control time\\
  \texttt{/Robott1/pose} & \texttt{PoseStamped} & Trunk marker position and orientation & Read the latest transformed pose\\
  \texttt{/low\_state} & \texttt{LowState} & Joint angles, velocities and gyroscope & Read one complete state message\\
  \texttt{/joint\_ctrl} & \texttt{LowCmd} & 23 joint targets and feedback gains & Publish once per successful policy step\\
  \bottomrule
  \end{tabularx}
\end{table}

\subsection{What the timestamps measure}

Both optical pose streams pass through a VRPN client on the robot. With server timestamps disabled, the client stamps each pose on receipt using the host wall clock. Each ROS callback also records the local monotonic clock at entry. Thus a pose has two times, the client stamp $s_i$ and the callback arrival $r_i$. The latter includes any intervening software delay. Neither timestamp establishes the camera exposure time.

For \texttt{LowState}, the reader records callback arrival on the same monotonic clock. A single message supplies angular velocity from the trunk gyroscope and the angles and velocities of all 23 joints. The reader rejects incomplete or nonfinite data. It copies these signals together, independently of the trunk pose. No interpolation pairs a joint sample with a pose, and no separate IMU clock offset is estimated.

\subsection{Mapping a control step to the shuttle clock}

The policy uses a monotonic clock for control ticks. At startup, two monotonic reads $c^-$ and $c^+$ bracket a wall-clock read $w$. The fixed offset $\beta$ and the query time $t_k$ for a monotonic control tick $c_k$ are
\begin{equation}
 \beta=w-\tfrac12(c^-+c^+),\qquad t_k=c_k+\beta .
 \label{eq:deploy-clock}
\end{equation}
A common integer-second origin is subtracted before conversion to floating-point seconds to preserve precision in $t_k-s_i$. This clock conversion leaves the delay from image acquisition to the VRPN client unknown.

At callback entry, a wall-clock read $w_i$ gives the shuttle message age $a_i=w_i-s_i$. The receiver requires a matching court frame, a positive and strictly increasing stamp, and $0\leq a_i\leq100$\,ms. At monotonic processing time $c$, queued poses with $a_i+(c-r_i)>350$\,ms are discarded. The difference $c-r_i$ accounts for queueing. Motion estimates use differences between header stamps.

A separate process publishes a tracking snapshot every 20\,ms. If the buffer is busy or a snapshot contains a measurement newer than the requested time, the controller can reuse its cached snapshot. Appendix~\ref{sec:deploy-tracker} describes how the tracker obtains a position from this snapshot.

\subsection{Transferring the striking policy}

A motion-tracking policy first guides the T1 into its ready stance and follows the final reference pose for five seconds. At handoff the controller switches to the FreeStrike striking actor $\pi_\theta$, trained with proximal policy optimization in Isaac Lab. The actor weights and frozen observation statistics come from a single RSL-RL striking checkpoint. The entry policy uses separate weights.

The striking actor takes the 94-dimensional observation
\begin{equation}
 \begin{aligned}
 \mathbf o_k=\big[&
 \psi_k,\ \mathbf p^{\rm root}_k-\mathbf p_{\rm fix},\
 \widehat{\mathbf p}_{k-4:k},\ \boldsymbol\omega^B_k,\ \mathbf g^B_k,\\
 &\mathbf q_k-\mathbf q_0,\ \dot{\mathbf q}_k,\ \mathbf a_{k-1}\big].
 \end{aligned}
 \label{eq:deploy-observation}
\end{equation}
The trunk rotation in Eq.~\eqref{eq:deploy-trunk} determines heading $\psi_k$ relative to $+x$ and the unit gravity vector $\mathbf g^B_k$ in trunk axes. Root displacement from $\mathbf p_{\rm fix}=(0,0,0.7)\,\mathrm m$ and the five shuttle positions use court axes. The remaining terms are gyroscope readings, relative joint angles, joint velocities and the previous raw action in training order.

At handoff the previous action is zero and the first shuttle query fills all five slots. Each subsequent inference uses the latest four positions and the new estimate, ordered from oldest to newest. The history advances only after action and target validation. Five consecutive steps span 80\,ms.

\subsection{Joint commands}

The striking actor has three hidden layers of 512, 256 and 128 units with ELU activations and a linear output layer. Given training statistics $\boldsymbol\mu,\boldsymbol\sigma$, the raw action and hardware target are
\begin{equation}
 \begin{aligned}
 \mathbf a_k&=\pi_\theta\big((\mathbf o_k-\boldsymbol\mu)\oslash\boldsymbol\sigma\big),\\
 \mathbf q^{\rm cmd}_k&=\mathbf q^{\rm hw}_0+\mathbf s\odot(P\mathbf a_k).
 \end{aligned}
 \label{eq:deploy-action}
\end{equation}
Here $P$ permutes the joints into hardware order and $\mathbf s$ scales offsets from the nominal angles $\mathbf q^{\rm hw}_0$. The command uses fixed gains (Table~\ref{tab:deploy-gains}), zero desired velocity and zero feedforward torque. The policy retains the unscaled action $\mathbf a_k$.

\begin{table}[!htbp]
\centering
\caption{Joint gains and action scales (rad per unit).}
\label{tab:deploy-gains}
\small
\begin{tabular*}{0.72\linewidth}{@{\extracolsep{\fill}}lrrrr@{}}
\toprule
Group & Axes & $s$ & $K_p$ & $K_d$\\
\midrule
Head & 2 & 3.078 & 1.137 & 0.136\\
Shoulders and elbows & 8 & 1.073 & 17.846 & 2.130\\
Waist, hip roll and yaw & 5 & 1.126 & 30.201 & 3.605\\
Hip pitch & 2 & 1.493 & 33.093 & 3.950\\
Knees & 2 & 1.624 & 40.174 & 4.795\\
Ankle pitch & 2 & 1.506 & 42.896 & 2.560\\
Ankle roll & 2 & 1.181 & 12.869 & 2.560\\
\bottomrule
\end{tabular*}
\end{table}

\section{Tracking the Incoming Shuttle}
\label{sec:deploy-tracker}

A shuttle traveling at 10\,m/s covers 30\,cm in 30\,ms. If the policy sees a stale position twice in its five samples, it can infer a sudden stop followed by a jump. The tracker must compensate for measurement age while distinguishing free flight from motion in a player's hand.

\subsection{Which position enters the policy?}
\label{sec:deploy-query}

A snapshot contains the last accepted position $\mathbf p_m$ at $t_m$, local velocity $\mathbf v_m$, motion state and an optional flight curve $\mathbf F$. The software defaults to a 10\,ms prediction lead. All 53,217 logged queries used zero lead and targeted $t_k$ in Eq.~\eqref{eq:deploy-clock}.

For age $\delta=t_k-t_m\leq20$\,ms the policy receives $\mathbf p_m$. This freshness threshold is independent of the control period. For older samples the tracker extrapolates over $h=\min(\delta,H)$ with $H=350$\,ms,
\begin{equation}
 \widehat{\mathbf p}_k=\mathbf p_m+
 \begin{cases}
 \mathbf F(h)-\mathbf F(0) & \text{flight with a fit},\\
 h\mathbf v_m+\tfrac12 h^2\mathbf g & \text{flight without a fit},\\
 \tau(1-e^{-h/\tau})\mathbf v_m & \text{other motion},\\
 \mathbf 0 & \text{stationary}.
 \end{cases}
 \label{eq:deploy-query}
\end{equation}
Here $\mathbf g$ is gravitational acceleration. During confirmed flight, the difference $\mathbf F(h)-\mathbf F(0)$ anchors the forecast to the last measurement even when the curve misses that point. If the curve is unavailable, gravity alone updates the velocity. For motion without confirmed flight, the velocity decays with $\tau=150$\,ms, limiting drift when the shuttle slows or stops.

Beyond $H$, the tracker holds the endpoint and flags the estimate as degraded. Only the resulting position enters the policy. A query leaves the measurement history and its timestamps unchanged.

\subsection{Which measurements update the track?}
\label{sec:deploy-accept}

Before accepting a new pose $\mathbf z_i$ at stamp $s_i$, the tracker applies the query rule to its \emph{previous} state, yielding $\widehat{\mathbf p}^{-}(s_i)$. For $d=s_i-t_m>0$, it sets the pose aside if $d>H$ or if
\begin{equation}
 \|\mathbf z_i-\widehat{\mathbf p}^{-}(s_i)\|>
 r_0+u_0\min(d,H),
 \label{eq:deploy-gate}
\end{equation}
where $r_0=0.15$\,m and $u_0=0.5$\,m/s. A subsequent point consistent with the existing track clears the suspect point.

Two successive suspect points can establish a new track after a real change of direction or a prolonged gap. Their time separation $\Delta t$ must be at most 80\,ms and their distance at most $r_0+v_{\max}\Delta t$, with $v_{\max}=70$\,m/s. A consistent pair replaces the old history and resets flight estimation. Otherwise only the newer suspect point remains pending.

A least-squares slope over the last 100\,ms of accepted positions gives $\mathbf v_m$, capped at $v_{\max}$. Fewer than two points or a span below 8\,ms gives zero velocity. Until flight is confirmed, speeds below 0.35\,m/s select the stationary branch and higher speeds select the decaying-velocity branch.

\subsection{When is a flight forecast justified?}

At contact, velocity can change abruptly while position remains continuous. The flight estimator keeps its own history to allow a change of trajectory without discarding the position track. Every 20\,ms it considers only the newest accepted position, provided the stamp has advanced.

\textbf{Detecting a change of motion.}
A constant-acceleration Kalman filter tests the innovation $\boldsymbol\nu$ relative to its covariance $S$ using $D^2=\boldsymbol\nu^\top S^{-1}\boldsymbol\nu$. The estimator buffers a point if $D^2>40$ or the confirmed flight curve misses it by over 10\,cm. Accepted updates with $D^2>11.34$ use four times the nominal measurement covariance (3\,mm standard deviation per axis).

Three or more buffered points spanning 10--50\,ms can restart the flight estimator. Their linear fit must have speed at most $v_{\max}$ and root-mean-square error (RMSE) at most 15\,mm, at least 15\,mm below the filter's latest position error. This restart affects only flight estimation. A point accepted by the position check in Sec.~\ref{sec:deploy-accept} remains available even if the flight estimator sets it aside.

\textbf{Testing for free flight.}
A candidate requires at least three points within 100\,ms spanning at least 20\,ms, 8\,cm of net travel and a speed of at least 2.5\,m/s. Three fits serve distinct roles. Constant velocity provides a baseline for nearly uniform motion. A quadratic trajectory estimates curvature independently of the drag law. A gravity and linear-drag fit tests whether flight explains the data better than uniform motion and supplies the preferred forecast.

Each fit uses up to 200\,ms of data and requires at least six samples spanning 60\,ms. For time $s$ relative to the last fitted sample, the solution of $\dot{\mathbf v}=\mathbf g-\lambda\mathbf v$ is
\begin{equation}
 \mathbf F(s)=\mathbf b+\phi(s)\mathbf v_0+
 \frac{s-\phi(s)}{\lambda}\mathbf g,\quad
 \phi(s)=\frac{1-e^{-\lambda s}}{\lambda}.
 \label{eq:deploy-flight}
\end{equation}
At $s=0$ the fitted position and velocity are $\mathbf b$ and $\mathbf v_0$. The limit $\lambda\to0$ gives ballistic motion. Three iterations of Huber-weighted least squares fit each $\lambda$ in $\{0,0.03,0.08,\allowbreak 0.15,0.3,0.6,1.0,1.8\}\,\mathrm{s}^{-1}$. Fits above 3\,cm RMSE are discarded. The lowest-error drag fit takes priority, followed by the best remaining fit. The simulator uses quadratic drag.

\textbf{Confirming flight.}
A positive test requires a drag-fit speed of at least 3.8\,m/s and RMSE $e\leq25$\,mm, improving on any valid constant-velocity fit by at least 1\,mm. The RMSE about the mean position must exceed $\max(2e,9\,\mathrm{mm})$. The quadratic fit must give acceleration of magnitude at least $3\,\mathrm{m/s^2}$ and lie within $18\,\mathrm{m/s^2}$ of $\mathbf g-\lambda_{\rm eff}\mathbf v$ at the window midpoint for some $\lambda_{\rm eff}\in[0,12]\,\mathrm{s}^{-1}$. This check uses midpoint velocity from the quadratic fit.

Three positive tests within the last four candidate updates confirm flight once enough samples are available and no contact is pending. Candidates expire after 180\,ms. Flight ends if speed estimated over at least 60\,ms stays at or below 1\,m/s for 40\,ms. A gap over 50\,ms resets confirmed flight on receipt of the next sample. Until then, Eq.~\eqref{eq:deploy-query} can still use the last snapshot.

\section{Reconstruction During Measurement Gaps}
\label{sec:deploy-replay}

An offline replay tests how accurately the tracker reconstructs a withheld shuttle position near the net. Each comparison uses the same recorded approach and accepted history.

\subsection{Identifying incoming trajectories}

The replay dataset comprises 84 incoming feeds from 25 sessions with one striking policy. This protocol evaluates position reconstruction rather than outgoing-shot success (Sec.~\ref{sec:exp-real}) and is separate from the single-recording replay in Sec.~\ref{sec:tracking-evaluation}. A feed is detected when a pair of samples at most 250\,ms apart brackets a crossing from $x>0$ to $x\leq0$ at an interpolated height above 0.25\,m.

The approach speed along $-x$ must lie between 2 and 45\,m/s, estimated over the bracket extended by 45\,ms on each side. Detections are separated by more than 450\,ms. These criteria select evaluation events offline. The tracker receives no crossing signal.

\subsection{Paired replay protocol}

For each crossing, the second sample of the pair supplies a reference position $\mathbf z_*$ and its timestamp $t_*$. Replay starts with an empty tracker one second before $t_*$. The recorded arrival times determine when messages become available. Every 20\,ms, on a grid aligned to $t_*$, the tracker processes only the messages received by that step.

For a gap $G$, input stops at $t_*-G$. The tracker then answers one query at $t_*$ using Eq.~\eqref{eq:deploy-query}. The target sample is withheld throughout. The last accepted position can predate the cutoff, so the actual age $\delta$ can exceed $G$. At $G=100$\,ms the median age was 110\,ms.

Two baselines use the same accepted history. Holding returns $\mathbf p_m$. Constant velocity returns $\mathbf p_m+\min(\delta,H)\mathbf v_m$, using the same local velocity and horizon as the tracker. For method $j$, the position error $E_j$ and paired reduction $\Delta E$ relative to constant velocity are
\begin{equation}
 E_j=\|\widehat{\mathbf p}_j(t_*)-\mathbf z_*\|_2,\quad
 \Delta E=E_{\rm velocity}-E_{\rm tracker}.
 \label{eq:deploy-error}
\end{equation}
Degraded estimates count toward the results. Targets with no initial position are omitted for all methods (Table~\ref{tab:deploy-replay}).

All targets come from the same optical system. Reconstruction error cannot establish absolute localization accuracy or the effect on closed-loop returns.

\begin{table}[!htbp]
\centering
 \caption{Position reconstruction at the incoming crossing. Each method reports the median and 95th percentile of Euclidean error in centimeters. $N$ counts common targets out of 84 feeds. Age refers to the last accepted measurement at the query.}
 \label{tab:deploy-replay}
 \small
 \renewcommand{\arraystretch}{1.12}
 \setlength{\tabcolsep}{3pt}
 \begin{tabular*}{\linewidth}{@{\extracolsep{\fill}}rrrrrrrrrr@{}}
 \toprule
 \multicolumn{2}{c}{Replay} & \multicolumn{2}{c}{Age (ms)} &
 \multicolumn{2}{c}{Hold (cm)} & \multicolumn{2}{c}{Constant velocity (cm)} &
 \multicolumn{2}{c}{Tracker (cm)}\\
 \cmidrule(lr){1-2}\cmidrule(lr){3-4}\cmidrule(lr){5-6}\cmidrule(lr){7-8}\cmidrule(lr){9-10}
 $G$ (ms) & $N$ & Median & P95 & Median & P95 & Median & P95 & Median & P95\\
 \midrule
 20  & 84 & 29.98 & 49.97 & 12.82 & 30.82 & 2.80 & 6.78 & \textbf{2.07} & 6.92\\
 60  & 84 & 69.99 & 108.54 & 31.55 & 58.67 & 6.87 & 14.10 & \textbf{2.80} & 13.03\\
 100 & 84 & 109.99 & 129.97 & 50.49 & 92.44 & 12.43 & 25.49 & \textbf{5.59} & 21.95\\
 200 & 84 & 210.00 & 272.49 & 101.06 & 180.61 & 39.30 & 96.48 & \textbf{18.46} & 86.36\\
 300 & 82 & 310.01 & 349.34 & 156.71 & 269.39 & 83.58 & 174.09 & \textbf{76.57} & 192.38\\
 \bottomrule
 \end{tabular*}
\end{table}

\clearpage
\subsection{Reconstruction accuracy}

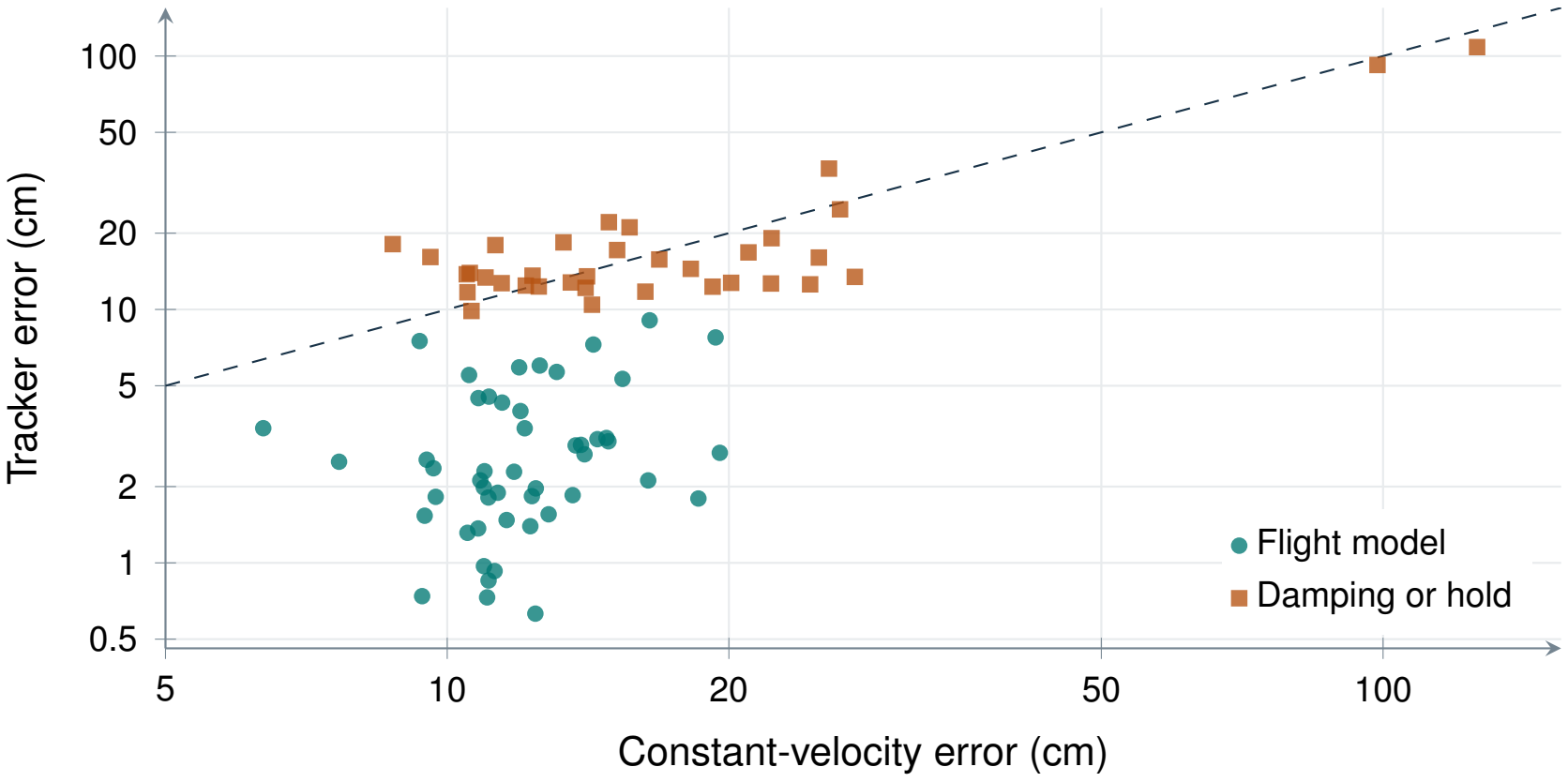
\begin{figure}[!htbp]
\centering
\begingroup
\definecolor{pairInk}{HTML}{193348}
\definecolor{pairTeal}{HTML}{007873}
\definecolor{pairAmber}{HTML}{B65312}
\begin{tikzpicture}
\begin{loglogaxis}[
    width=.63\linewidth,height=6.1cm,
    xmin=5,xmax=155,ymin=.46,ymax=155,
    xtick={5,10,20,50,100},ytick={.5,1,2,5,10,20,50,100},
    xticklabels={5,10,20,50,100},yticklabels={0.5,1,2,5,10,20,50,100},
    xlabel={Constant-velocity error (cm)},ylabel={Tracker error (cm)},
    tick label style={font=\scriptsize\sffamily},label style={font=\footnotesize\sffamily},
    axis line style={pairInk!60},tick style={pairInk!60},axis lines=left,
    minor tick num=0,grid=major,major grid style={pairInk!10},
    clip=true,mark size=1.45pt,
    legend style={draw=none,fill=white,at={(.98,.02)},anchor=south east,
                  font=\sffamily\scriptsize,cells={anchor=west},inner sep=2pt}
]
\addplot[no marks,dashed,pairInk,forget plot] coordinates {(5,5) (155,155)};
\addplot[only marks,mark=*,color=pairTeal,opacity=.78,
  unbounded coords=discard,filter discard warning=false]
  table[col sep=comma,x=linear_cm,y=flight_cm]{appendices/deployment/pairs_100ms.csv};
\addlegendentry{Flight model}
\addplot[only marks,mark=square*,color=pairAmber,opacity=.78,
  unbounded coords=discard,filter discard warning=false]
  table[col sep=comma,x=linear_cm,y=other_cm]{appendices/deployment/pairs_100ms.csv};
\addlegendentry{Damping or hold}
\end{loglogaxis}
\end{tikzpicture}
\endgroup
\caption{Each point compares two estimates of the same held-out shuttle position at a 100\,ms gap. Points below the diagonal favor the tracker. Both axes use logarithmic scales.}
\label{fig:deploy-pairs}
\end{figure}

The tracker had the lowest median error at all five gaps. At 100\,ms, its error was smaller than that of constant velocity on 69 of 84 feeds (Fig.~\ref{fig:deploy-pairs}). The two medians were 5.59 and 12.43\,cm, respectively.

At 100\,ms, the median of $\Delta E$ was 7.38\,cm. A percentile bootstrap with 10,000 draws of whole sessions with replacement gave a 95\% interval of 6.44--8.73\,cm. Among the 78 feeds with crossing brackets up to 30\,ms, 66 favored the tracker.

At 100\,ms, 49 queries used a flight curve, 34 used damped velocity and one held the endpoint. The median errors for the flight and damped branches were 2.36 and 13.68\,cm. Different motion histories trigger each branch, so these conditional errors alone cannot isolate the contribution of drag modeling.

\subsection{Limits of longer forecasts}

At 300\,ms, only 17 of 82 scored targets used a flight curve. The tracker's 95th-percentile error reached 1.92\,m, above the 1.74\,m of constant velocity. Constant velocity also had a slightly lower 95th percentile at 20\,ms.

With two seconds of history, all 84 targets were available at 300\,ms. The tracker median remained similar (76.74\,cm), but the 95th percentiles reversed order (2.11\,m for the tracker, 2.50\,m for constant velocity). Long-gap tail errors were sensitive to initialization.

\end{document}